# DENFIS-Informed Reanalysis-Based Wind Speed Forecasting for MPPT Control

**Floyd L. Mabiala[1,2], Atanda Raji[3], Mohamed T.E. Kahn[1,3] and Clement N. Nyirenda[2,4]**

[1] Energy Institute, Cape Town 7535, South Africa
[2] Department of Computer Science, University of the Western Cape, Cape Town 7535, South Africa
[3] Electrical, Electronic and Computer Engineering, Cape Peninsula University of Technology, Cape Town 7535, South Africa
[4] eResearch Office, University of the Western Cape, Cape Town 7535, South Africa

Corresponding author: Floyd L. Mabiala (e-mail: 3755563@myuwc.ac.za)

## Abstract

Maximum Power Point Tracking (MPPT) in variable-speed Wind Energy Conversion Systems (WECSs) remains challenging under stochastic wind conditions due to nonlinear system dynamics and the reactive nature of conventional controllers. This paper presents a historical wind data-informed and forecast-augmented Dynamic Evolving Neuro-Fuzzy Inference System based MPPT controller for a Permanent Magnet Synchronous Generator (PMSG)-based WECS. Historical wind-speed data from Cape Town are used to develop the DENFIS controller, while a Focused Time-Delay Neural Network (FTDNN) predicts wind-speed variations to support anticipatory control. The proposed approach is evaluated in MATLAB/Simulink under Regions II and III operating conditions. Results show that the controller maintains the optimal tip-speed ratio and power coefficient while ensuring stable power regulation under high wind speeds. Compared with the baseline DENFIS model using measured wind-speed inputs, the forecast-assisted controllers maintain comparable tracking performance and energy-conversion efficiency, while reducing peak, rise, and delay times by more than 98%. These results demonstrate that integrating wind-speed forecasting with DENFIS enhances transient response and reduces control lag, making the proposed framework a promising solution for intelligent MPPT control in PMSG-based WECSs.

# 1. Introduction

In the wind power industry, wind energy conversion systems (WECSs) are expected to maximize electrical power generation while minimizing overall operational and maintenance costs [1,2]. Among the various WECS configurations, variable-speed variable-pitch (VSVP) wind turbine systems have demonstrated superior performance over fixed-speed or fixed-pitch architectures. VSVP systems offer higher power extraction, reduced drivetrain mechanical stress, improved power quality, and enhanced overall system efficiency [2]. Consequently, modern utility-scale wind turbines increasingly rely on VSVP control architectures, which allow flexible co-optimization of rotor speed and blade pitch angle across fluctuating wind regimes. To maximize aerodynamic efficiency, the turbine rotor must continuously operate at an optimal rotational speed corresponding to the prevailing effective wind speed [3]. This objective is achieved through Maximum Power Point Tracking (MPPT) control strategies, which maintain the power coefficient near its theoretical maximum [2,4]. The dynamic tracking capability of the MPPT controller directly dictates the energy harvesting capability, stability, and lifetime degradation of the WECS. However, optimizing MPPT performance under stochastic and turbulent wind environments presents several fundamental challenges: *(i) Spatial and Temporal Wind Variability:* Wind speed measurements taken at a single point (via nacelle anemometer) fail to represent the effective spatial wind velocity distributed across the large rotor swept area [5] [6]. This measurement discrepancy introduces modeling errors and phase lags into the control loop [5][7]; *(ii) Mechanical Load Fluctuations:* Rapid gustiness and turbulence induce severe mechanical torque ripples throughout the drivetrain [4], accelerating structural fatigue, component degradation, and operational expenses; *(iii) Reactive Control Limitations:* Conventional MPPT algorithms (P&O, TSR, INC) and standard data-driven controllers are inherently reactive [8]. Because control actions are executed only *after* wind speed variations have propagated through the turbine dynamics, these systems exhibit phase delays, transient tracking oscillations, and cumulative energy losses during abrupt wind shifts.

In our previous work [9], some of these limitations were addressed by deploying a Dynamic Evolving Neuro-Fuzzy Inference System (DENFIS), which offered high tracking accuracy, reduced computational overhead, and real-time online rule adaptation. Despite these strengths, two critical bottlenecks remained:

- *Cold-Start Rule Uncertainty:* The original DENFIS model relied on synthetic initialization data. Consequently, the initial fuzzy rule base lacked site-specific aerodynamic knowledge, causing transient tracking errors and slow convergence during early operation [10][11].

- *Feedback Phase Lag:* The controller remained fundamentally reactive, responding to wind variations only after aerodynamic torque disturbances altered rotor dynamics [12] [13].

To resolve these challenges, this paper presents a novel *forecast-anticipatory DENFIS MPPT* framework for a PMSG-based WECS. Historical wind-speed data obtained from the Western Cape are used to develop a site-specific DENFIS controller whose evolving rule base reflects realistic local wind characteristics. Furthermore, a Focused Time-Delay Neural Network (FTDNN) is employed to generate short-term wind-speed forecasts that are subsequently used as inputs to the MPPT controller. By incorporating forecasted wind information into the control framework, the proposed approach shifts the MPPT paradigm from a purely reactive strategy toward a forecast-anticipatory operating mode, enabling the controller to respond to impending wind-speed variations rather than relying solely on measured disturbances. This approach aims to mitigate feedback phase lag, improve transient response, reduce power fluctuations, and provide a more realistic assessment of intelligent MPPT performance under practical wind conditions.

1. *Site-Informed DENFIS Development:* A DENFIS-based MPPT controller is developed using one year of realistic Western Cape wind-speed data, enabling the fuzzy rule base to capture local wind characteristics and reducing the uncertainty associated with synthetic controller initialization.

2. *Forecast-Anticipatory MPPT Framework:* A Focused Time-Delay Neural Network (FTDNN) is implemented to generate wind-speed forecasts from historical measurements. The forecasted wind-speed profiles are subsequently used to drive the MPPT controller, introducing a forecast-anticipatory control mechanism that reduces the dependence on purely reactive responses and mitigates phase-lag effects associated with rapidly varying wind conditions.

3. *Multi-Regime Performance Assessment:* The proposed framework is evaluated under both Region II (maximum power extraction) and Region III (rated-power regulation) operating regimes, providing a comprehensive assessment of controller behavior across the full operating range of the wind turbine.

4. *Comparative Evaluation Under Forecast Uncertainty*: A systematic comparison is conducted between Actual-DENFIS, FTDNN-DENFIS, and FTDNN-ANN configurations using realistic wind-speed data. Performance is assessed in terms of tracking accuracy, transient response, power regulation capability, error indices, and energy-conversion efficiency, thereby quantifying the impact of wind-speed prediction uncertainty on MPPT performance.

The remainder of this paper is organized as follows. Section 2 presents the modeling of the PMSG-based WECS. Section 3 describes the wind-speed forecasting approach. Section 4 introduces the MPPT control strategy. Section 5 outlines the simulation framework. Section 6 presents and discusses the simulation results. Finally, Section 7 concludes the paper and provides directions for future research.

## 2. Modeling of PMSG-Based WECS

This section provides an overview of the wind energy conversion system modeling equations.

### 2.1. Wind Turbine Modeling

The amount of power generated by the WT is given by [14,15]:

$$P_{Turbine} = \frac{1}{2} \, \rho \, \pi \, r^2 C_p \, (\lambda, \theta) v_W^3 \tag{1}$$

where $\rho$, is the air density, and $A = \pi \, r^2$ is the swept area of the wind turbine rotor. Here, $r$ is the radius of the wind turbine rotor, wind velocity $(v_w)$ [16].

$$\lambda = \frac{\omega_m \, r}{V_W} \tag{2}$$

Where $\omega_m$ is the angular speed and $\beta = \theta$ the blade pitch angle [17], The $C_p$ power coefficient and tip speed ratio $\lambda$. For each $\theta$ value, there is a certain value of tip speed ratio $\lambda_r$ for which the power coefficient $C_p$ is at its maximum. If the values ($\lambda$) and ($\theta$) are given, $C_p(\lambda, \theta).$ can be approximated as in [18]:

$$C_p(\lambda, \theta) = 0.22 \left( \frac{116}{\lambda_i} - 0.4\theta - 5 \right) exp \left( -\frac{12.5}{\lambda_i} \right) \tag{3}$$

$$\frac{1}{\lambda_i} = \frac{1}{\lambda + 0.08\,\theta} - \frac{0.035}{1 + \theta^3} \tag{4}$$

The mechanical power generated by a wind turbine can be regulated within a specific wind speed operating range, commonly divided into four regions, spanning from the cut-in to cut-out wind speed, explained in [19,20].

## 2.2. PMSG Modeling

The PMSG includes a permanent magnet rather than an excitation winding, which results in a smaller pole pitch and compatibility with low-speed applications. The (d-q) axis stator voltages, denoted by $V_{dm}$ and $V_{qm}$, respectively, can be expressed as [21] [14,15].

$$V_{dm} = -R_s i_{dm} - \lambda_d + \omega_e \psi_{qm} \tag{5}$$

$$V_{qm} = -R_s i_{qm} + \lambda_q - \omega_e \psi_{dm}, \tag{6}$$

and the voltage across the (d-q axis) inductor is proportional to the time rate of change as:

$$\lambda_d = L_d \frac{di_d}{dt} \tag{7}$$

$$\lambda_d = L_q \frac{di_q}{dt}, \tag{8}$$

and the flux components are given as:

$$\psi_{dm} = L_d i_{dm} + \psi_f \tag{9}$$

$$\psi_{qm} = L_d i_{qm}, \tag{10}$$

where $R_s$ is the stator winding resistance; $i_{dm}$ and $i_{qm}$ are the d- and q-axis stator currents, respectively; $\omega_e$ is the electromagnetic speed of $dq$ reference frame; $L_q$ and $L_q$ are the (d-q) axis stator inductances, respectively; $\psi_f$ is the rotor flux linkage. The electromagnetic torque generated $(T_e)$ from the PMSG can be expressed as:

$$T_e = \frac{3}{2} n_p \left[ \psi_{dm} - \psi_{qm} i_{qm} \right], \tag{11}$$

By substituting (9) and (10) in (11), $T_e$ becomes:

$$T_e = \frac{3}{2} n_p [\psi_f i_{qm} - i_{dm} i_{qm} (L_d - L_q)] \tag{12}$$

And the motion’s Eq of the mechanical systems where the derivative of $\omega_r$ for can be given as:

$$\frac{d}{dt} \omega_r = \frac{1}{J} (T_e - F\omega_r - T_m) \tag{13}$$

$$T_e = F\omega_r + T_m + J \frac{d}{dt} \omega_r \tag{14}$$

Where $n_p$, $F$, $\omega_r$ , $J$, *and* $T_m$ *are* number of pole pairs, viscous friction, rotor speed, moment of inertia and the shaft mechanical torque respectively.

## 3. Wind Speed Forecasting

Wind speed forecasting plays an important role in improving the dynamic performance, stability, and energy harvesting capability of WECS [6]. As an anticipatory control mechanism, wind forecasting enables the controller to respond proactively to imminent wind variations rather than reacting only after disturbances occur [22]**.** Since the wind power generation process is highly nonlinear and strongly dependent on stochastic wind behavior, generator torque dynamics, and aerodynamic interactions, accurate prediction of wind speed can significantly enhance MPPT performance and output power smoothness [6,23]**.** Here a wind speed forecasting is incorporated into the control framework as a feed-forward anticipatory signal. By predicting future wind behavior ahead of time, the controller pre-adjusts its operating point before disturbances arrive.

### 3.1. Forecasting Controller Design

To achieve MPPT control, a Focused Time-Delay Neural Network (FTDNN)-DENFIS-Proportional Integral (FTDNN-DENFIS-PI) controller is developed using inputs such as wind speed, pitch angle, DC voltage, and DC output current. These inputs are compared with the desired power and reference current to regulate system performance. Considering the time delay associated with wind speed measurements at the turbine, a wind speed reanalysis approach is adopted to proactively predict one-step-ahead wind speed [4,24]**.** The overall control architecture of the wind turbine system comprises a PMSG-based wind turbine, an uncontrolled rectifier, and a DC-DC converter supplying a resistive load. The DC-DC converter operates under a dedicated control strategy. The controller integrates an FTDNN for wind speed forecasting with an MPPT-based for duty cycle control. This combined approach utilizes both the DENFIS algorithm and a PI controller to enhance system efficiency and dynamic response.

### 3.2 Focused Time-Delay Neural Network (FTDNN)

Time series prediction estimates future values from historical data. Although conventional statistical models are widely used [23,25], neural networks provide an effective approach for modeling nonlinear and time-varying wind speed patterns. Neural networks are classified as static or dynamic[22]. Static feed-forward networks rely only on current inputs, whereas dynamic networks incorporate past inputs, outputs, or states, making them more suitable for time-dependent forecasting. This study employs a Focused Time-Delay Neural Network (FTDNN) for wind-speed prediction. FTDNN is a dynamic feed-forward network that integrates a tapped delay line into a multilayer feed-forward architecture [25] [26]. Using delayed input signals, the network learns temporal wind speed variations more effectively than static networks. Delays of 1-5 and a hidden layer of 10 neurons were used. The network was trained using the Levenberg-Marquardt backpropagation algorithm because of its fast convergence and effectiveness in nonlinear forecasting. The FTDNN architecture is shown in Fig. 1.

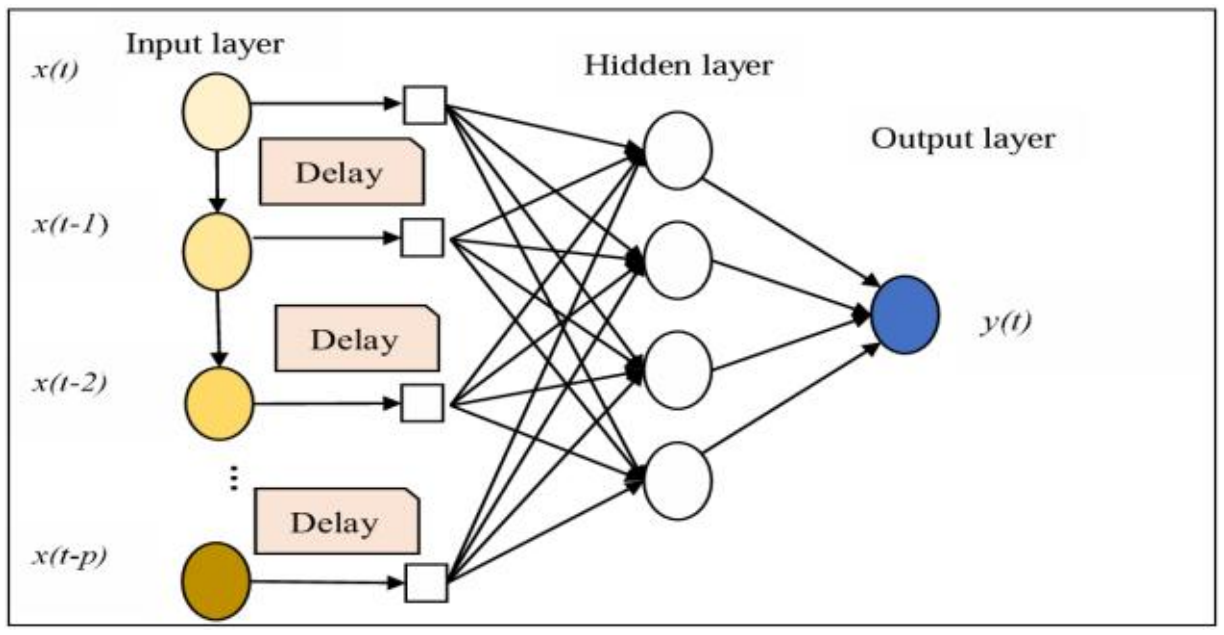

**Figure. 1.** The structure of focused time-delay neural network

## 4. MPPT Control

Maximum Power Point Tracking (MPPT) is used to maximize energy extraction from a wind energy conversion system under varying wind conditions. In this work, a DENFIS-PI-based MPPT controller is employed to regulate the operating point of the PMSG-based WECS, while an FTDNN model provides forecast wind-speed information to support forecast-anticipatory operation.

### 4.1. DENFIS Algorithm

DENFIS is a hybrid neuro-fuzzy technique combining neural network learning capability with fuzzy logic interpretability in a dynamically evolving framework [27][28]. It evolves its structure incrementally, creating and updating fuzzy rules on the fly as new data arrives [28]. Data samples arrive sequentially as $(x_i; y_i)$, where $y_i$ is the target output at instance $i$, and $\hat{y}_i$ is the output estimated by DENFIS for input $x_i$ [29,30]. Table 1 presents the pseudo-code for a step process of the DENFIS algorithm.

**Table 1** presents the pseudo-code for a step process of the DENFIS algorithm.

---

Input: $X(t) \in \mathbb{R}^n$ (feature vector), $y(t) \in \mathbb{R}$ (target)<br>
Hyperparameters: m(max), $\theta$, $\eta$, $K$, $\sigma_0$<br>
Pruning: $\lambda$ (utility decay), U(min), A(min)<br>
Output: $\hat{y}(t) \in \mathbb{R}$ (predicted output)

---

Initialize: $R \leftarrow \emptyset$, $m \leftarrow 0$, $t \leftarrow 0$// [Step 1]<br>
for each arriving sample $(X(t), y(t))$ do<br>
  $t \leftarrow t + 1$<br>
  if $m = 0$ then // Bootstrap first rule// // [Step 2]<br>
    Create rule: $c_1 \leftarrow X(t)$, $\sigma_1 \leftarrow \sigma_0$, $w_1 \leftarrow [y(t),0,0]$, $A_1 \leftarrow 0$, $U_1 \leftarrow 1$<br>
    $m \leftarrow 1$; return $y(t)$<br>
  end if<br>
  Compute distances: $d_i = \|X(t) - c_i\|$, $i = 1, \ldots, m$ // [Step 3]<br>
  Find winner: $i^* = \text{arg_min } d_i$ // [Step 4]<br>
  if $d_{i^*} > \theta$ and $m < m_{max}$ then // Novelty test [Step 5]<br>
    Create rule: $c_{new} \leftarrow X(t)$, $\sigma_{new} \leftarrow \sigma_0$, $w_{new} \leftarrow [y(t),0,0]$<br>
    $m \leftarrow m + 1$; return $y(t)$<br>
  end if<br>
  Update winning rule $i^*$ [Step 6]:<br>
    $c_i^* \leftarrow c_i^* + \eta(X(t) - c_i^*)$ // center shift<br>
    $\sigma_i^* \leftarrow \max(\sigma_i^* + \eta(\text{mean}|X(t) - c_i^*| - \sigma_i^*), \sigma_{min})$ // width adapt<br>
    $y_i^* = w_0 + w_1 x_1 + w_2 x_2$ // local linear output<br>
    $e \leftarrow \text{clip}(y(t) - y_i^*, -e_{max}, e_{max})$ // clipped error

```
    $w_i^* ← w_i^* + η · e · [1, x_1, x_2]$ // consequent update
  Update all rules i = 1, …, m [Steps 7–8]:
    $A_i ← A_i + 1$; $U_i ← λ · U_i$ // age & decay utility
    $U_i^* ← U_i^* + 1$ // reward winner
  Prune inactive rules [Step 9]:
    for i = 1 to m do
      if $A_i$ > A_min and $U_i$ < U_min and m > 1 then
        remove rule i; m ← m − 1
      end if
    end for
  Prediction phase [Step 10]:
    Select R_K: indices of K nearest rules by $d_i$
    $μ_i = exp(−‖X(t)−c_i‖^2 / 2σ_i^2)$,  i ∈ R_K // Gaussian MF
    $y_i = w_0 + w_1x_1 + w_2x_2$ // local output per rule
    if $Σμ_i ≈ 0$ then ŷ(t) ← mean($y_i$)
    else ŷ(t) ← $Σ (μ_i · y_i) / Σμ_i$ // defuzzification
    end if
  return ŷ(t)
end for
```

## 4.2. Proportional Integral (PI)

The Proportional-Integral (PI) controller is the most widely adopted feedback mechanism in control systems [31]. It continuously calculates an error value as the difference between a desired setpoint and a measured process variable. A PI controller consists of two primary components: the proportional (P) term and the integral (I) term. While using a standalone proportional controller typically results in a persistent deviation or steady-state error, the integration of the integral term effectively eliminates this error over time [31] [32].

## 4.3. FTDNN-DENFIS-PI MPPT Control Objective

The MPPT control algorithm is employed to capture maximum power from the wind turbine when the rotor speed is below its rated value [9]. When the rotor speed surpasses the rated level, a rotor power control strategy should be engaged. Since each wind speed corresponds to a specific optimal turbine speed, the system is designed to operate at the maximum power point to ensure the highest possible energy extraction. In this work, DENFIS acts as a predictor, while a PI controller regulates the duty cycle. Specifically, the DENFIS algorithm takes the FTDNN predicted wind speed $(v *_w)$ and blade pitch angle $(\theta)$, which in practice are measured by anemometer and pitch encoder respectively, selected as input variables, and the optimal reference power $(P^*)$ is defined as the single output [33,34]. This configuration enables the controller to implicitly learn the optimal $(v *_{w,} \theta) \rightarrow P^*$ relationship without relying on explicit aerodynamic modeling or complex mathematical formulations. The estimated reference power $(P^*)$ is then used to generate a reference current, which is compared with the measured diode current, [35], the resulting error signal is subsequently fed into the PI-based inner current control loop of a DC-DC boost converter. From Equation (16)-(17), the reference current is formulated as a function of the estimated mechanical power and the DC-link voltage. The torque $(T_e)$ caused by the wind turbine can be computed as:

$$T_e = \frac{P_m}{\omega_r} = \frac{1}{2} \rho \frac{C_p(\lambda, \theta)\, \pi R^3}{\lambda} {v_w}^3 \tag{15}$$

Thus,

$$T_e = I_{ref} = \frac{P^*}{\omega_r} \tag{16}$$

*Similarly*

$$I_{ref} = \frac{P^*}{V_{dc}} \tag{17}$$

Current control systems use measured wind speed from an anemometer. However, in practice, wind speed changes continuously [29]. Here, to capture its real-time value and enhance power optimization, the effective wind speed is estimated using the previously described forecasting method. The block diagram of the proposed MPPT technique is presented in Fig 2.

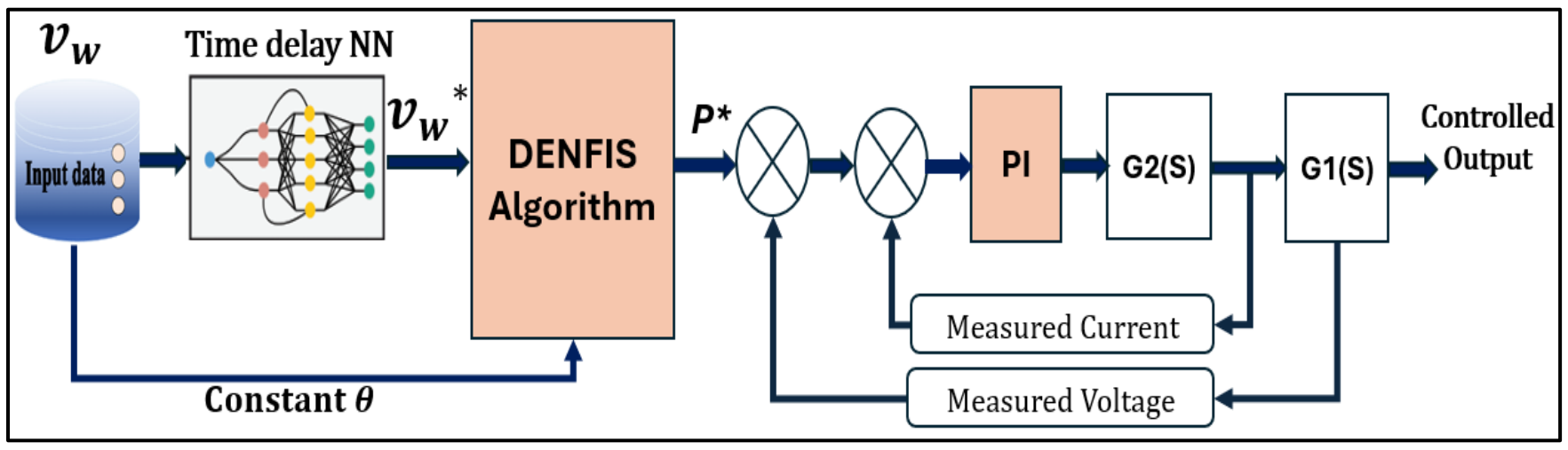

**Figure 2.** Proposed DENFIS-PI controller strategy.

## 5. Simulation Framework

This section describes the experimental framework used to implement and evaluate the proposed DENFIS-PI-based MPPT controller. It outlines the software platform, system configuration, input definition, offline model development process, hyperparameter selection, and performance evaluation criteria.

### 5.1 Software Environment and Simulation Setup

The proposed intelligent MPPT controllers were implemented in MATLAB/Simulink (R2024a), selected for its flexibility in algorithm development and integration of power system components. Simulations were executed on a Lenovo computer equipped with 8 GB RAM and a 12th Gen Intel Core i3-1215U processor (1.20 GHz, 4 cores/6 threads).

### 5.2 System Configuration and Input Definition

The WECS is configured as a 3kW small-scale generation system consisting of a wind turbine, a PMSG, an uncontrolled diode rectifier, and a DC–DC boost converter. The turbine parameters were selected to ensure near-optimal energy capture, with a maximum power coefficient Cp = 0.401 and optimal tip-speed ratio and $\lambda = 7.105$. A 4-pole pair PMSG was used. Detailed system parameters are provided in Table 2 [36], and the complete set of simulation conditions is illustrated in Figure 3.

**Table 2:** Parameters of the PMSG-WT system

| Wind turbine | Value and unit | PMSG | Value and unit | Boost converter | Value and unit |
|---|---|---|---|---|---|
| Radius | 1.5048 m | Rated Power | 3 kW | L | 57 $mH$ |
| Air density | 1.225 $Kg/m^3$ | Pole pairs | 4 | $C_{in}$ | 0.468 $\mu F$ |
| Rated Power | 3 kW | Stator resistance (Rs) | 0.468 $\Omega$ | $f_s$ | 5000 Hz |
| $C_p$ | 0.401 | Stator inductance $Ld = Lq$ | 3.34 $mH$ | $R_L$ | 54 $\Omega$ |
| $\lambda$ | 7.105 | Moment of inertia (J) | 0.00496 $kg.m^2$ | $V_{in}$ | 200 Volts |

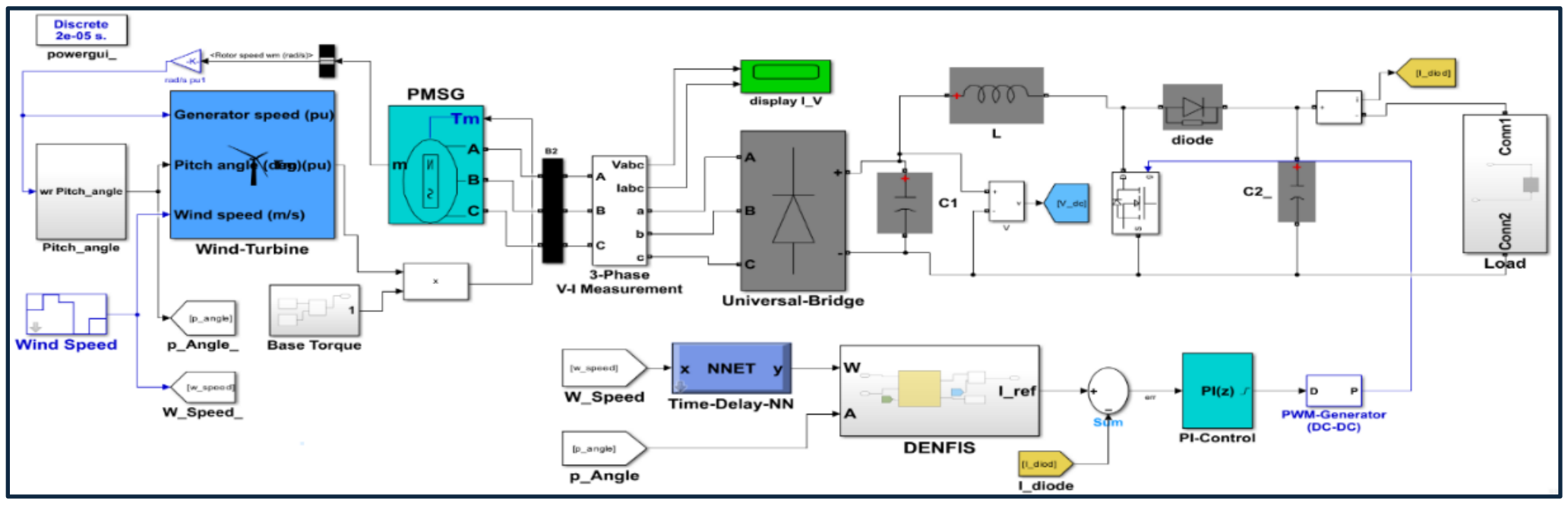

**Figure 3:** SIMULINK model for the proposed DENFIS based MPPT

## 5.3 WASA Wind Data Description and Collection

The Wind Atlas for South Africa (WASA) combines measured and reanalysis data to provide high-resolution wind resource information for research and renewable energy applications [37][38]. In this study, wind-speed data obtained from the WASA database were used to validate the proposed prediction-assisted FTDNN-DENFIS MPPT framework. The dataset consists of 10 m above ground level, wind-speed measurements collected from a monitoring site in Cape Town between 2 January and 31 December 2019, as illustrated in Fig. 4. To facilitate the forecasting process, the original dataset was resampled to 30-minute intervals, resulting in 17,473 samples with a data availability rate of 99.73%. The corresponding time-series and statistical characteristics are presented in Fig. 5(a)-(b). Wind speeds range from approximately 1 m/s to 25 m/s, highlighting the stochastic and highly variable nature of the wind resource. A FTDNN was employed for one-step-ahead wind-speed forecasting [25][26]. The dataset was partitioned into 70% training, 15% validation, and 15% testing subsets. The network predicts future wind-speed values using previous wind-speed observations and was trained using the Levenberg-Marquardt backpropagation algorithm. Forecasting performance was evaluated using the Mean Squared Error and the coefficient of determination. The FTDNN architecture consists of a single hidden layer with 10 hyperbolic tangent neurons and one sigmoid output neuron. The main training parameters are summarized in Table 3.

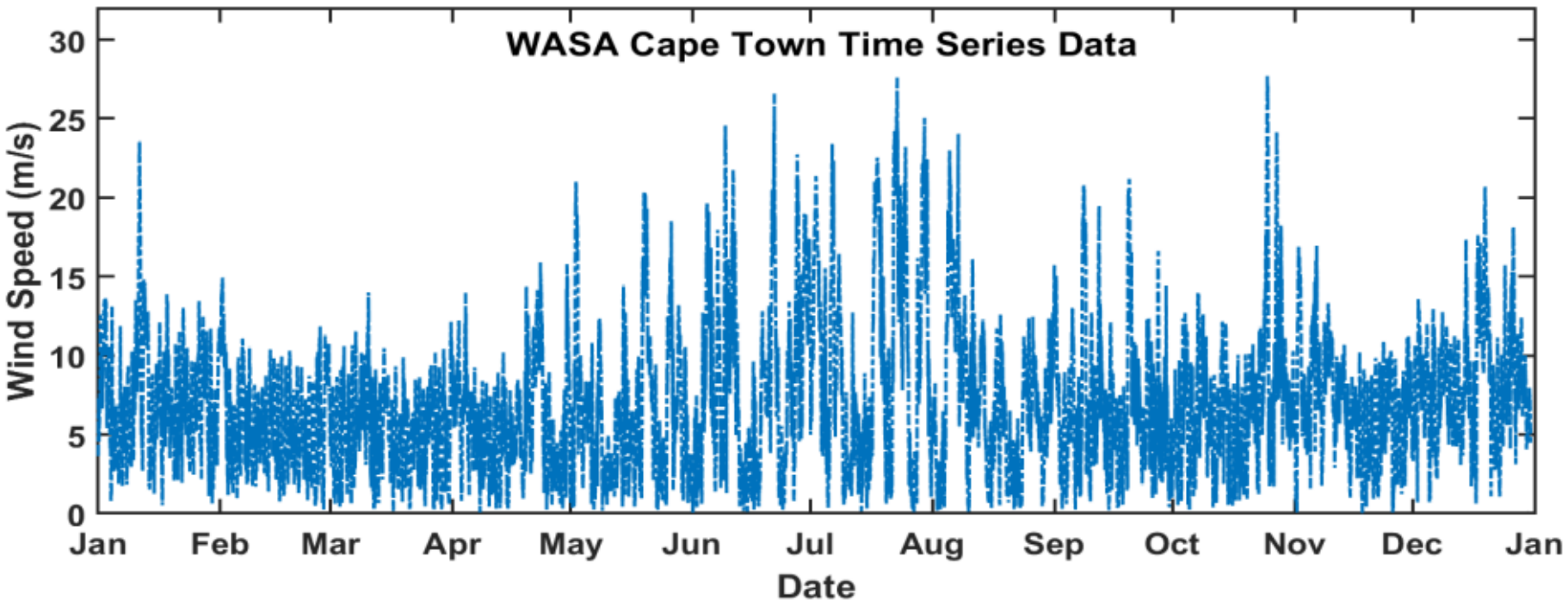

**Figure 4:** WASA for Cape Town 2019 Time Series Data

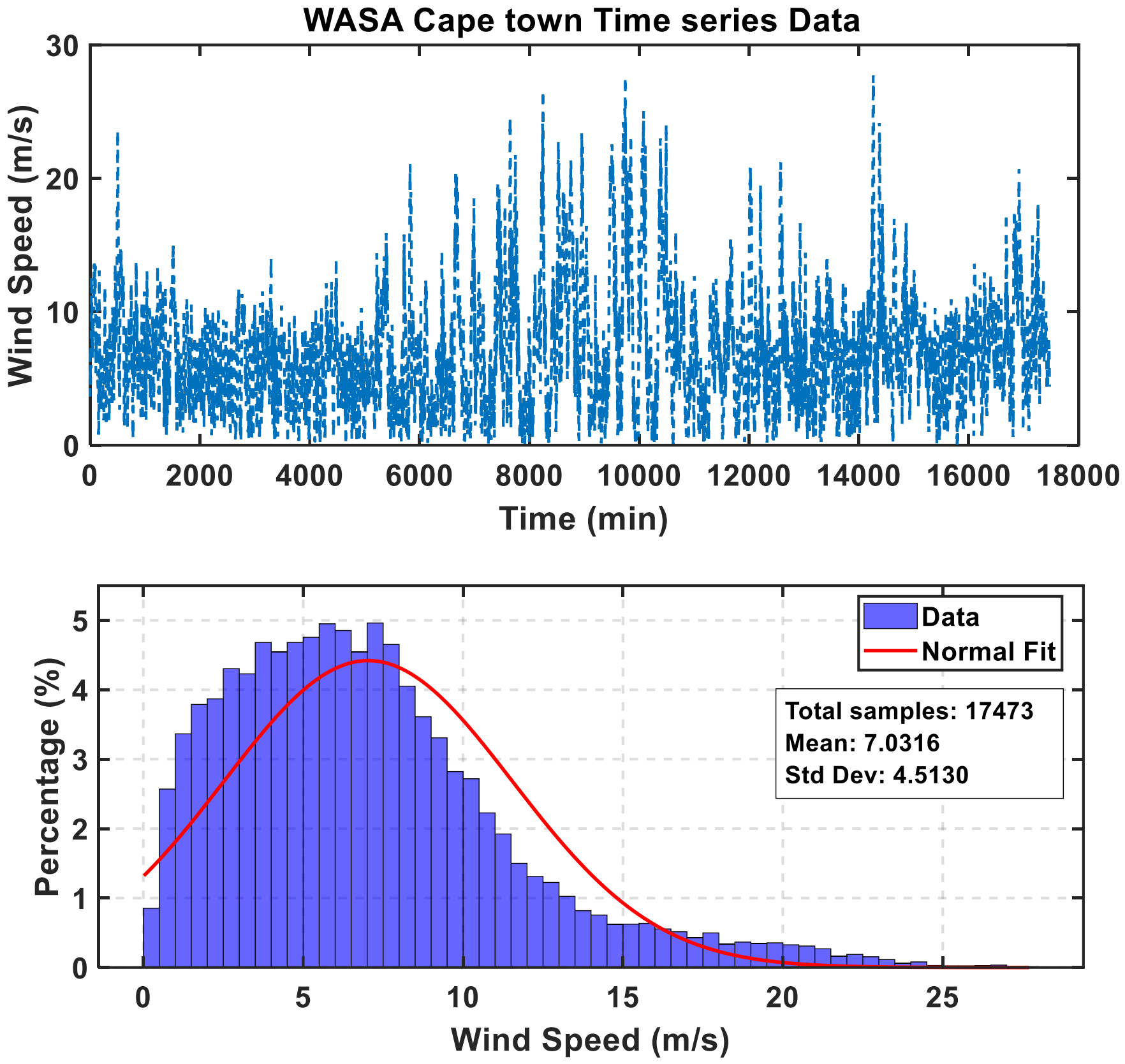

**Figure 5:** (a) WASA Time Series Data resampled in minutes, (b) Histogram distribution

**Table 3:** summary of the key training parameters

| Unit | Initial value | Stopped value | Target value |
| --- | --- | --- | --- |
| Epoch | 0 | 40 | 1000 |
| Performance | 112 | 1.69 | 0 |
| Gradient | 693 | 0.169 | 1e-07 |
| $\mu$ | 0.001 | 0.0001 | 1e+10 |

## 5.4 Hyperparameter Selection and Performance Evaluation Metrics

**(1)** An offline evaluation was conducted to initialize and assess the DENFIS model using real wind speed data, an aerodynamic wind turbine model, and pitch angle inputs. All variables were normalized to improve numerical stability and convergence. This phase aimed to: (i) evaluate the model’s ability to approximate the nonlinear relationship between inputs and optimal power, and (ii) determine hyperparameters that balance accuracy, complexity, and generalization. The DENFIS hyperparameters, namely the sensitivity threshold ($\theta$), number of nearest rules (K), learning rate $(lr)$, and initial cluster width ($\sigma$), were tuned systematically by minimizing prediction errors. The optimal configuration was selected using Mean Absolute Error (MAE), Mean Absolute Percentage Error (MAPE), and coefficient of determination ($R^2$).

(2) After the offline phase, the DENFIS model was integrated into the closed-loop MPPT framework and evaluated under dynamic real wind speed conditions. Simulations incorporated time-varying wind speed and pitch angle to assess real-time adaptation. The proposed controller was compared with the actual DENFIS controller under identical conditions. Performance was evaluated using statistical metrics, including Mean Squared Error (MSE), Root Mean Square Error (RMSE), and $R^2$, as well as MPPT-specific indicators such as tracking efficiency and steady-state error.

To evaluate controller performance, the system is partitioned in two regions, such as the *MPPT* (partial load) *region*, and the *constant power (full load) region*:

**Regions II, ($v \leq 12$ m/s)** - The MPPT Phase: In this region, the aim is maximum energy capture, i.e., MPPT efficiency, and show the MPPT control model performance and robustness. (i) Tip Speed Ratio ($\lambda$): should remain at $\lambda_{opt}$ (the optimal tip speed ratio for the turbine design). As wind speed changes, the controller adjusts generator speed to keep this ratio constant; (ii) Power Coefficient ($C_p$): Should remain at $C_{p,max}$ (around 0.59); (iii) MPPT robustness and aim: Perfect tracking performance. Any deviation from $C_{p,max}$ here directly represents the tracking error.

**Regions III,** ($v > 12$ m/s) - The Clamping Phase: In this region, the objective shifts to safety and power limitation: (i) Tip Speed Ratio ($\lambda$): should drop below $\lambda_{opt}$ as wind speed increases because the strategy intentionally prevents the rotor from speeding up endlessly; (ii) Power Coefficient ($C_p$): should spill downward away from $C_{p,max}$. Because $P_{rated} = \frac{1}{2}\rho A C_p v^3$, as $v^3$ grows, $C_p$ *must* decrease proportional to $1/v^3$ to keeping power constant; (iii) MPPT robustness and aim: Aerodynamic shedding / power curtailment working as expected.

## 6. Results and Discussion

This section presents and discusses the results obtained from the proposed approach. The evaluation is divided into three main parts: FTDNN performance evaluation, which trains the forecast wind speed; offline hyperparameters results, which assesses the performance of the DENFIS hyperparameters, and online simulation results, which demonstrate the behavior of the proposed model under real-time operating conditions of WECS.

### 6.1 Offline Results

Table 4 presents a comparative evaluation of the proposed model under different combinations of hyperparameters, including the initial $\sigma$, $lr$, $\theta$, and K neighbors. Model performance is assessed using MAPE, RMSE, MAE, and the coefficient $R^2$, together with the number of fuzzy rules generated. The results provide insight into the sensitivity of DENFIS to parameter tuning and guide the selection of appropriate initial values for online learning.

**Table 4:** Performance comparison of different hyperparameters values

| Model | Initial Sigma ($\sigma$) | Learning rate ($lr$) | Theta ($\theta$) | K-nearest neighbors | MAPE (%) | RMSE (kW) | MAE (kW) | $R^2$ | #Rule |
|---|---|---|---|---|---|---|---|---|---|
| **DENFIS1** | **0.08** | **0.05** | **0.09** | **7** | **6.86** | **0.250** | **0.171** | **0.99** | **58** |
| DENFIS2 | 0.08 | 0.05 | 0.09 | 5 | 6.83 | 0.251 | 0.172 | 0.99 | 58 |
| DENFIS3 | 0.08 | 0.05 | 0.09 | 3 | 7.00 | 0.260 | 0.178 | 0.99 | 58 |
| DENFIS4 | 0.10 | 0.05 | 0.09 | 3 | 7.05 | 0.260 | 0.178 | 0.99 | 58 |
| DENFIS5 | 0.30 | 0.10 | 0.09 | 3 | 9.16 | 0.360 | 0.239 | 0.98 | 58 |
| DENFIS6 | 0.30 | 0.15 | 0.09 | 3 | 7.97 | 0.362 | 0.205 | 0.98 | 57 |
| DENFIS6 | 0.30 | 0.05 | 0.09 | 3 | 8.92 | 0.338 | 0.226 | 0.98 | 58 |
| DENFIS8 | 0.30 | 0.05 | 0.12 | 3 | 10.22 | 0.401 | 0.256 | 0.97 | 45 |
| DENFIS9 | 0.08 | 0.05 | 0.12 | 7 | 8.59 | 0.369 | 0.251 | 0.98 | 45 |
| DENFIS10 | 0.08 | 0.05 | 0.18 | 7 | 18.67 | 0.610 | 0.433 | 0.95 | 19 |
| DENFIS11 | 0.30 | 0.05 | 0.12 | 5 | 9.00 | 0.360 | 0.231 | 0.98 | 45 |
| DENFIS12 | 0.08 | 0.05 | 0.12 | 5 | 8.59 | 0.369 | 0.251 | 0.98 | 45 |
| DENFIS13 | 0.08 | 0.10 | 0.09 | 5 | 8.09 | 0.296 | 0.209 | 0.98 | 57 |
| DENFIS14 | 0.08 | 0.10 | 0.09 | **7** | 8.21 | 0.305 | 0.212 | 0.98 | 57 |

The initial cluster radius strongly influences rule granularity; smaller values (0.08-0.10) yield the best performance, with DENFIS1-DENFIS4 achieving MAPE < 7.1%, RMSE ≈ 25-26, and ($R^2 \sim 0.99$). In contrast, larger $\sigma$ (0.30) increases prediction errors due to excessive smoothing, which limits the model’s ability to capture local nonlinearities. The learning rate governs adaptation speed, where 0.05 provides the most stable and accurate results, while higher values (0.10-0.15) slightly degrade performance despite maintaining acceptable ($R^2 \sim 0.98$), indicating reduced generalization from aggressive updates. The distance threshold $\theta$ introduces a trade-off between accuracy and complexity; lower values ($\theta = 0.09$) produce richer rule bases (~57-58 rules) and higher accuracy, whereas increasing $\theta$ reduces rule count (45 at $\theta = 0.12$ and 19 at $\theta = 0.18$) and degrades performance ($R^2 \sim 0.95$), reflecting underfitting. The influence of KNN is less pronounced, although values of 5-7 consistently outperform KNN = 3, suggesting improved robustness from a broader local neighborhood without added complexity. Notably, high-performing models maintain similar rule counts (57-58), indicating that accuracy gains arise primarily from effective parameter tuning rather than increased structural complexity, while reduced rule bases consistently correspond to lower accuracy. Overall, the combination $\sigma = 0.08$, $lr = 0.05$, $\theta = 0.09$, and KNN = 5-7 provides the best balance between accuracy, stability, and interpretability, and is recommended for this online DENFIS implementation. Figure 6 presents a comparison of the absolute errors and relative performance.

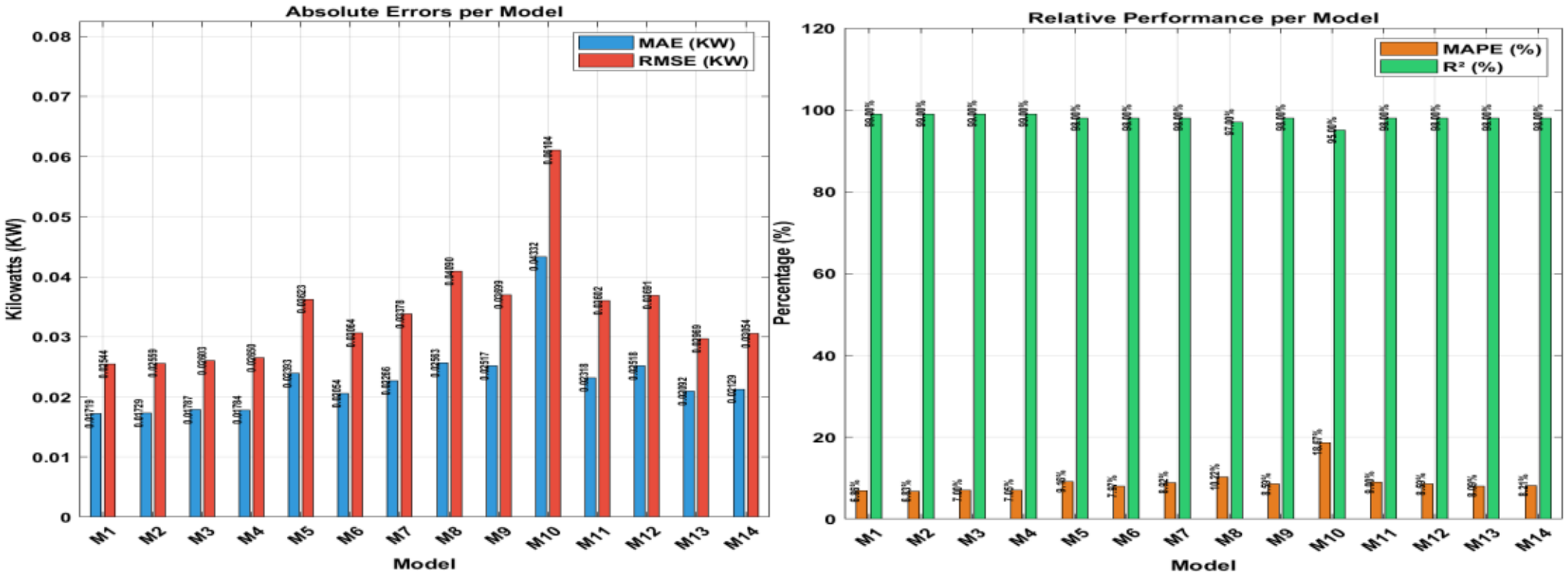

**Figure 6**: Comparison of Absolute errors and relative performance per model

## 6.2 Online Results and discussion

This section presents the online simulation results and the comparative performance assessment of the proposed prediction-assisted control strategy.

### (i) Predicted Wind Speed Analysis

The predicted wind-speed profile was used as the input to the MPPT controller. Therefore, the forecasting model was first evaluated to determine its prediction accuracy before assessing the controller performance. The prediction metrics presented in Table 5 and Fig 7 indicate satisfactory forecasting performance, with an MAE of 0.3533 m/s, RMSE of 0.5191 m/s, MAPE of 6.58%, and an $R^2$ value of 0.9825. These results demonstrate a strong correlation between the predicted and measured wind-speed data, with the low error values confirming the suitability of the forecasting model for controller input generation.

**Table 5**: Predicted wind speed performance metrics

| MAE (m/s) | RMSE | MAPE (%) | $R^2$ (%) |
|---|---|---|---|
| 0.3533 | 0.5191 | 6.578 | 0.9825 |

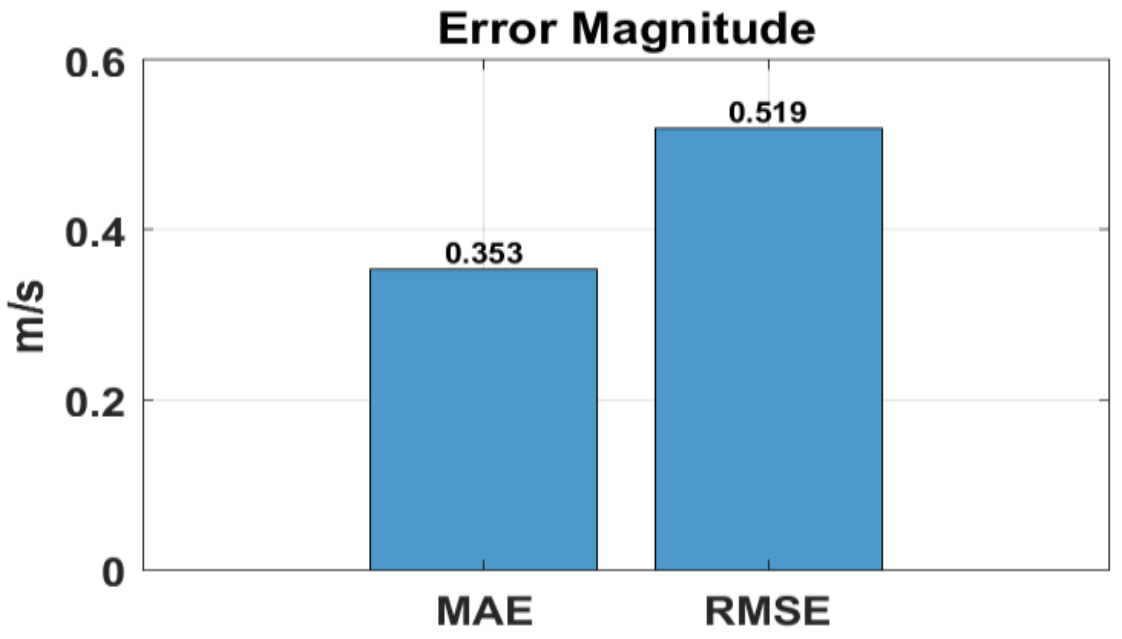

**Figure 7:** MAE and RMSE performance metrics

Figure 8 compares the actual and predicted wind-speed profiles, represented by the black and blue curves, respectively. The predicted wind-speed signal closely follows the measured wind-speed variations throughout the simulation period, indicating that the model successfully captures the overall trend and dynamic behavior of the wind resource. The high $R^2$ value of 98.25% further confirms the model's ability to represent the variability of the actual wind-speed signal with a high degree of accuracy. A closer examination of the highlighted regions provides further insight into the prediction performance. As shown in zoomed region, the actual and predicted wind-speed signals do not initially coincide. Specifically, the measured wind speed starts at approximately 3 m/s, whereas the predicted value is approximately 13 m/s. This discrepancy can be attributed to the initialization and transient response of TFDFNN at the beginning of the simulation. However, the prediction rapidly converges towards the actual signal as the model acquires sufficient historical information.

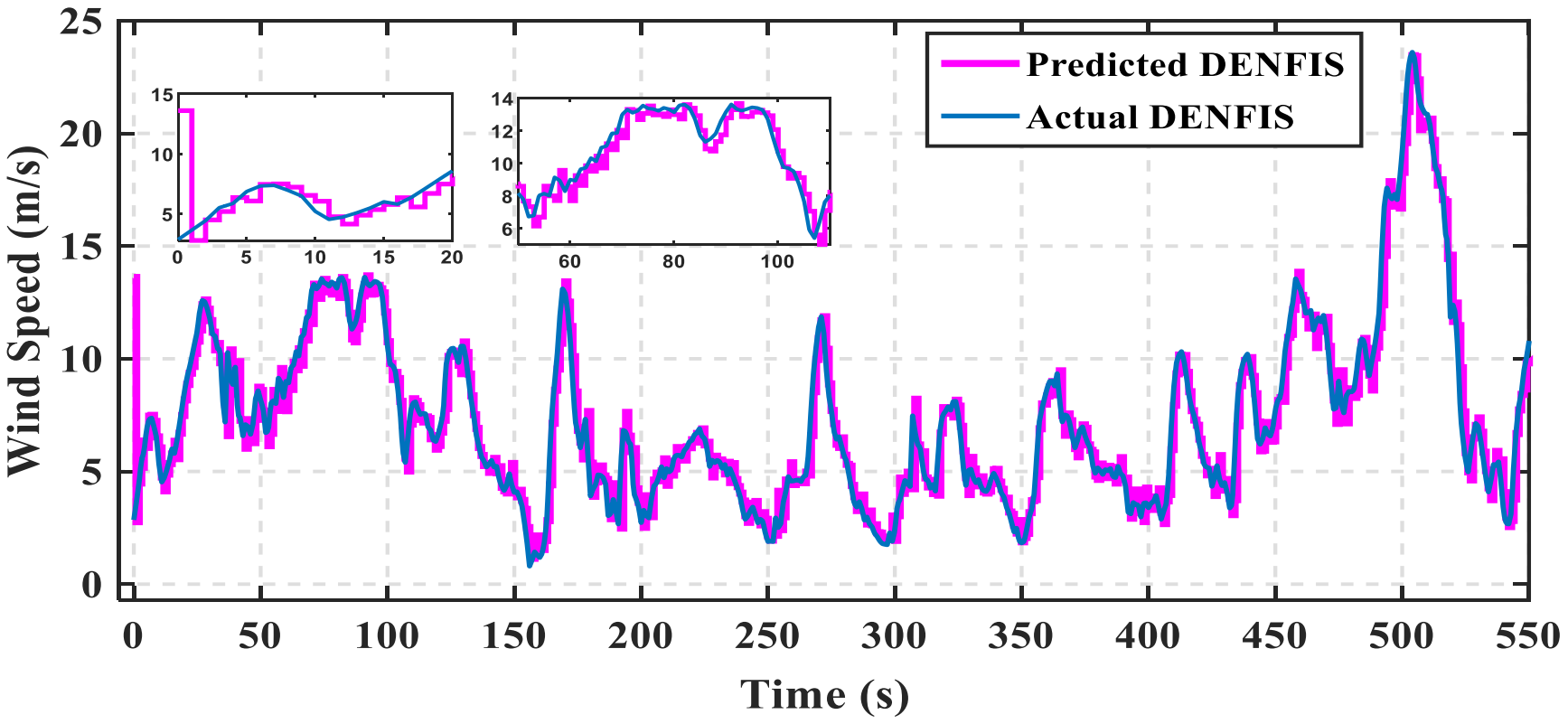

**Figure 8:** Predicted and Actual wind speed profile

- **Test 1: Isolating the Control Component**

An ablation study quantified the MPPT controller's impact on WECS-PMSG power extraction and operational stability.

In this test, the WECS-PMSG system is operated using the wind-speed profile without the MPPT control component. This baseline configuration allows the inherent response of the turbine-generator system to be examined in the absence of any active control strategy. The obtained results serve as a reference for assessing the effectiveness of the proposed MPPT schemes in enhancing power extraction, rotor-speed regulation, and overall system performance under variable wind conditions.

As shown in Fig. 9(a), the power coefficient ($C_p$) does not remain at the optimal operating values. Instead, it fluctuates significantly with changing wind speed, indicating that the turbine is unable to maintain the aerodynamic operating point required for maximum energy extraction. This behavior is expected because, without MPPT control, the generator speed is not continuously adjusted to preserve the optimal TSR in Fig. 9 (b), resulting in suboptimal aerodynamic efficiency and reduced power capture. A similar observation can be made from Fig. 10, where the output power remains substantially below the rated power of 3 kW, even during the interval between $t = 0$and $t = 100$s, when the wind speed exceeds the turbine rated wind speed of 12 m/s. This indicates that the available wind energy is not effectively converted into electrical power. The inability of the system to operate at the maximum power point confirms the necessity of an appropriate control strategy for extracting the available energy from the wind resource.

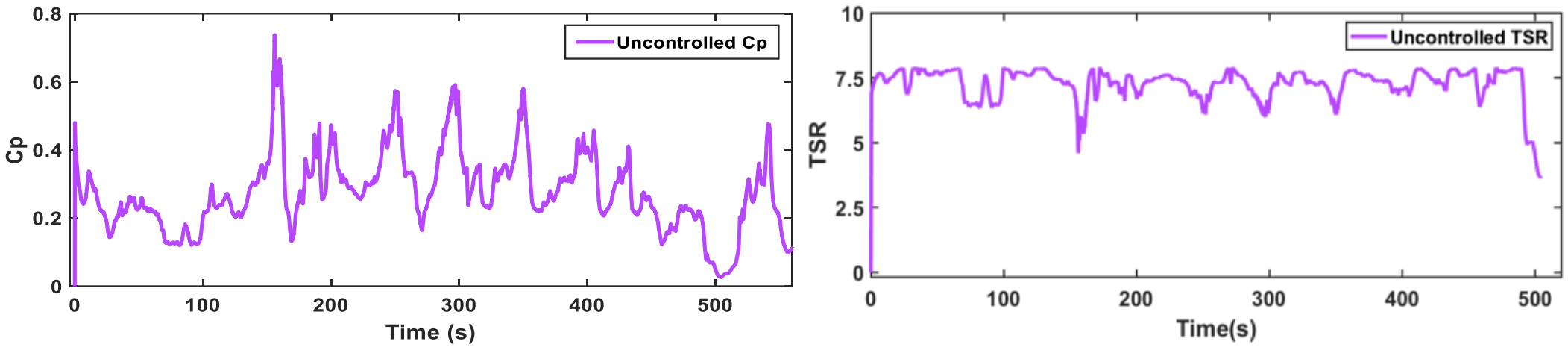

**Figure 9: (a)** Power coefficient (Cp), (b) Tip speed ratio (TSR)

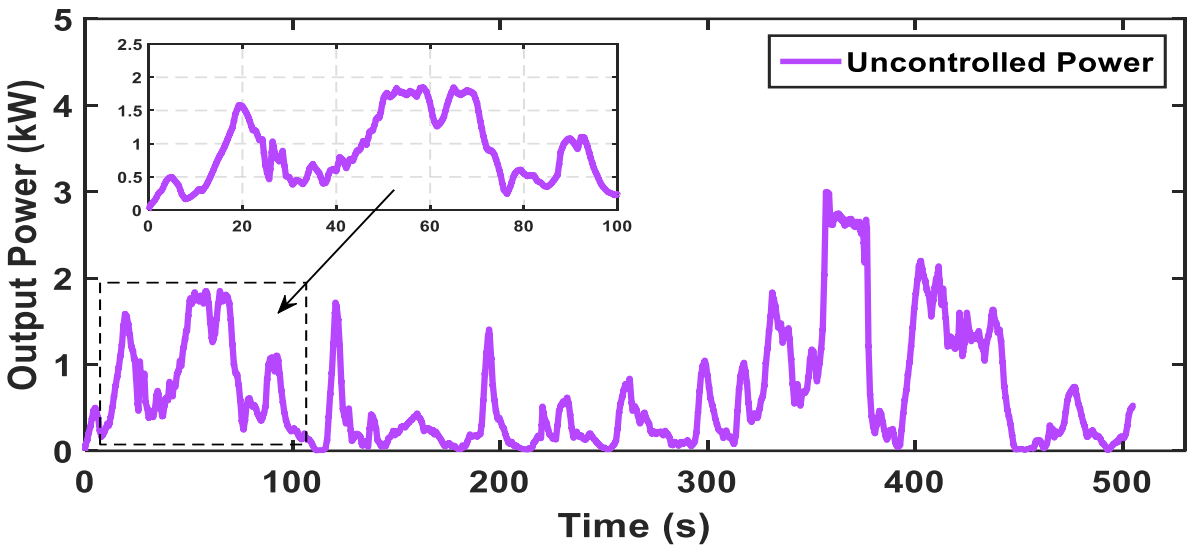

**Figure 10:** Converter power output

**Remark 1:** The inclusion of the *Isolating Control Component* test provides a baseline benchmark for evaluating MPPT performance. The results clearly demonstrate that, in the absence of a control system, the WECS cannot maintain optimal aerodynamic operation, leading to poor power-tracking performance and underutilization of the available wind energy. This highlights the critical role of MPPT control in maximizing energy capture and ensuring efficient operation of PMSG-based wind energy conversion systems.

- **Test 2: Forecast-Assisted MPPT Control component**

In this test, the WECS-PMSG system operates with the MPPT control component enabled. Instead of using the measured wind-speed data directly, a TDFNN forecasting model is employed to predict the wind speed, and the resulting predicted wind-speed profile is used as the input to the MPPT controller. The Actual is referred to a DENFIS model without a forecast wind speed input, and both FTDNN-ANN (blue) and FTDNN-DENFIS use forecast wind speed input. The Actual-DENFIS model refers to the baseline DENFIS controller driven by the measured (non-predicted) wind-speed signal, whereas both FTDNN-ANN and FTDNN-DENFIS utilize the forecasted wind-speed input.

### *Case 1:* MPPT Operation (Region II)

In Region II operation, the primary objective of the control system is to maximize energy extraction from the available wind resource. To achieve this, the MPPT controller continuously regulates the generator speed to maintain the optimal tip-speed ratio (TSR), thereby ensuring that the wind turbine operates at its maximum aerodynamic efficiency.

The power coefficient ($C_p$) and tip speed ratio (TSR), shown in Figs. 11 and 12, are first evaluated at a duty cycle of 0.35 to assess the effectiveness of the proposed control strategy. Subsequently, the electrical rotor speed ($\omega_e$) and output power ($P_o$), are examined, as presented in Figs. 13 and 14.

The FTDNN-ANN (blue) and FTDNN-DENFIS (red) responses are obtained using the predicted wind-speed profile as the controller input, whereas the Actual-DENFIS (black) response is generated using the measured wind-speed profile. This comparison provides insight into the impact of wind-speed prediction uncertainty on MPPT performance and enables the assessment of the proposed DENFIS controller under forecast-assisted operating conditions.

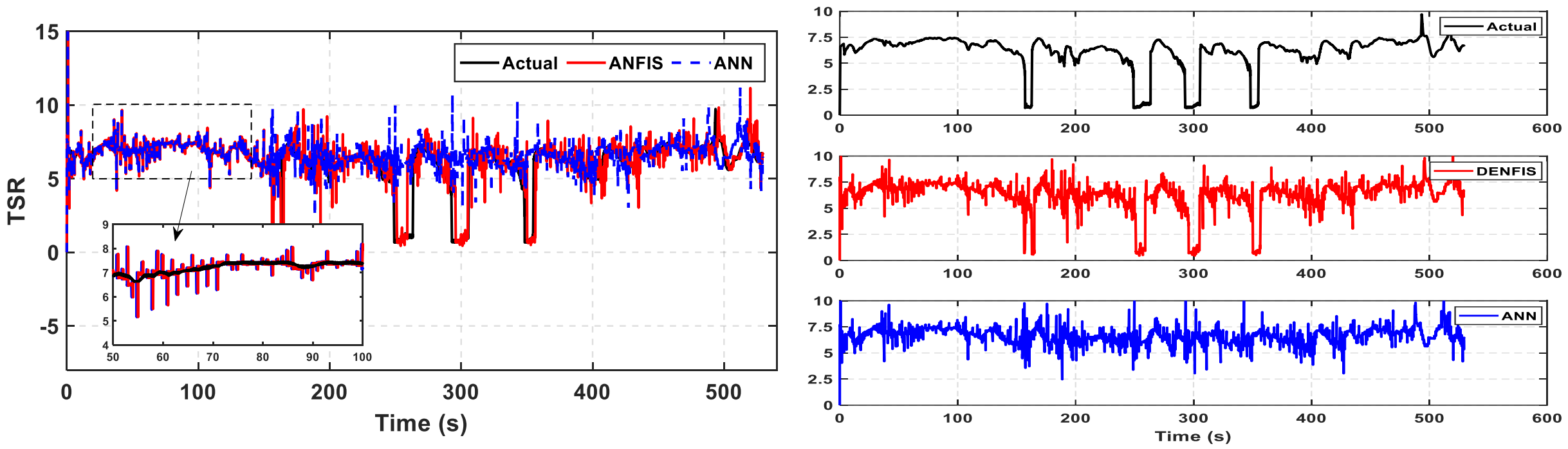

**Figure 11:** Tip speed ratio (TRS)

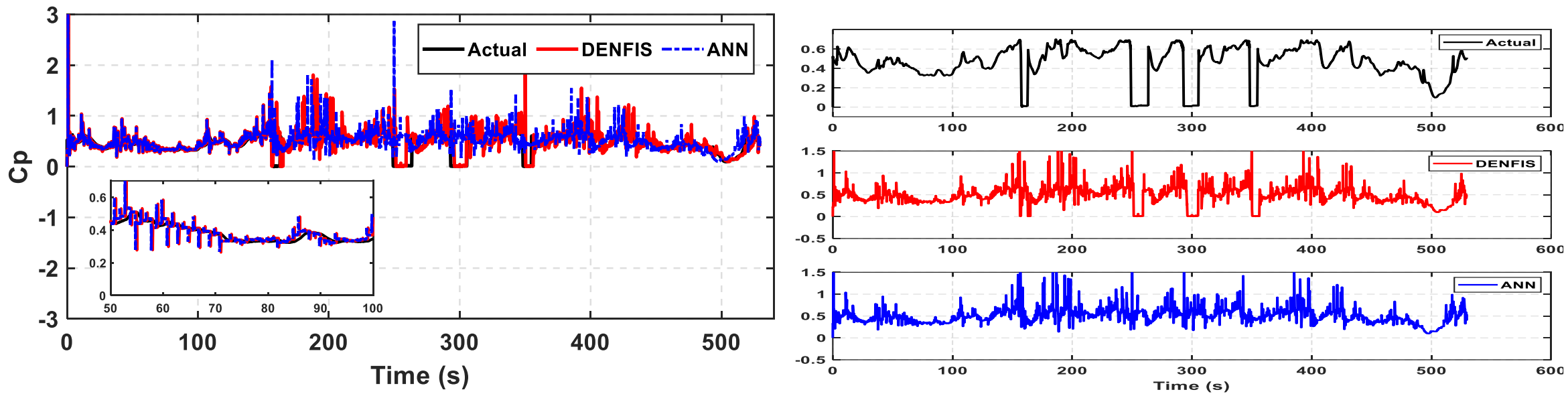

**Figure 12:** Power coefficient (Cp)

As depicted in Fig. 11, the TSR remains close to its optimal value of 7.51 despite variations in wind speed, indicating that the controller effectively regulates the generator speed to maintain optimal aerodynamic operation. Although the prediction-based ANN and DENFIS responses exhibit small oscillations resulting from forecasting errors, their trajectories remain close to the Actual-DENFIS response, demonstrating good tracking capability and robustness against prediction uncertainty. Similarly, Fig. 12 presents the power coefficient response, where $C_p$ is maintained near its optimum value of approximately 0.589 throughout the simulation period despite the fluctuations caused by the wind speed variation. This still confirms that maximum power extraction is successfully achieved even when forecasted wind-speed data are used. While fluctuations are observed in prediction-based responses, the controllers remain closer to the reference response obtained using measured wind-speed data. These variations are primarily attributed to inaccuracies in the predicted wind-speed signal rather than limitations of the MPPT control strategy itself.

In Fig. 13, the converter power response further validates the effectiveness of the three MPPT schemes: Actual-DENFIS, FTDNN-DENFIS, and FTDNN-ANN. All three models closely track the available wind energy, demonstrating efficient power conversion and transferring through the generator-converter system. The responses of FTDNN-DENFIS and FTDNN-ANN are nearly indistinguishable, indicating comparable tracking performance under predicted wind-speed conditions. A similar behavior is observed in Fig. 14, where the rotor-speed responses of the forecast-assisted models follow the predicted wind-speed profile while remaining close to the Actual-DENFIS response. The close agreement among the three models confirms that the proposed FTDNN-DENFIS strategy can effectively compensate for forecasting uncertainty and maintain operation near the optimal operating point, thereby preserving efficient energy extraction across the entire wind-speed range.

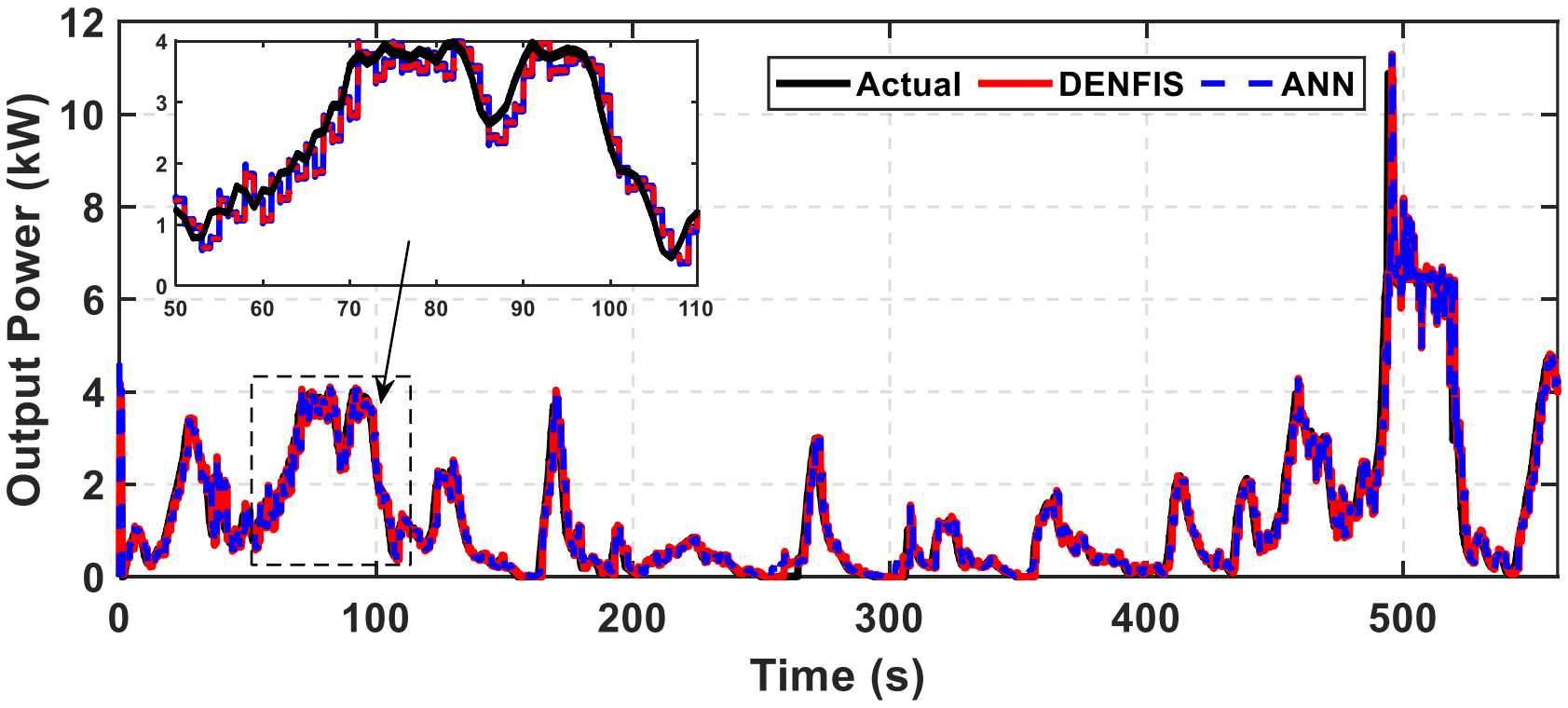

**Figure 13:** Converter output power

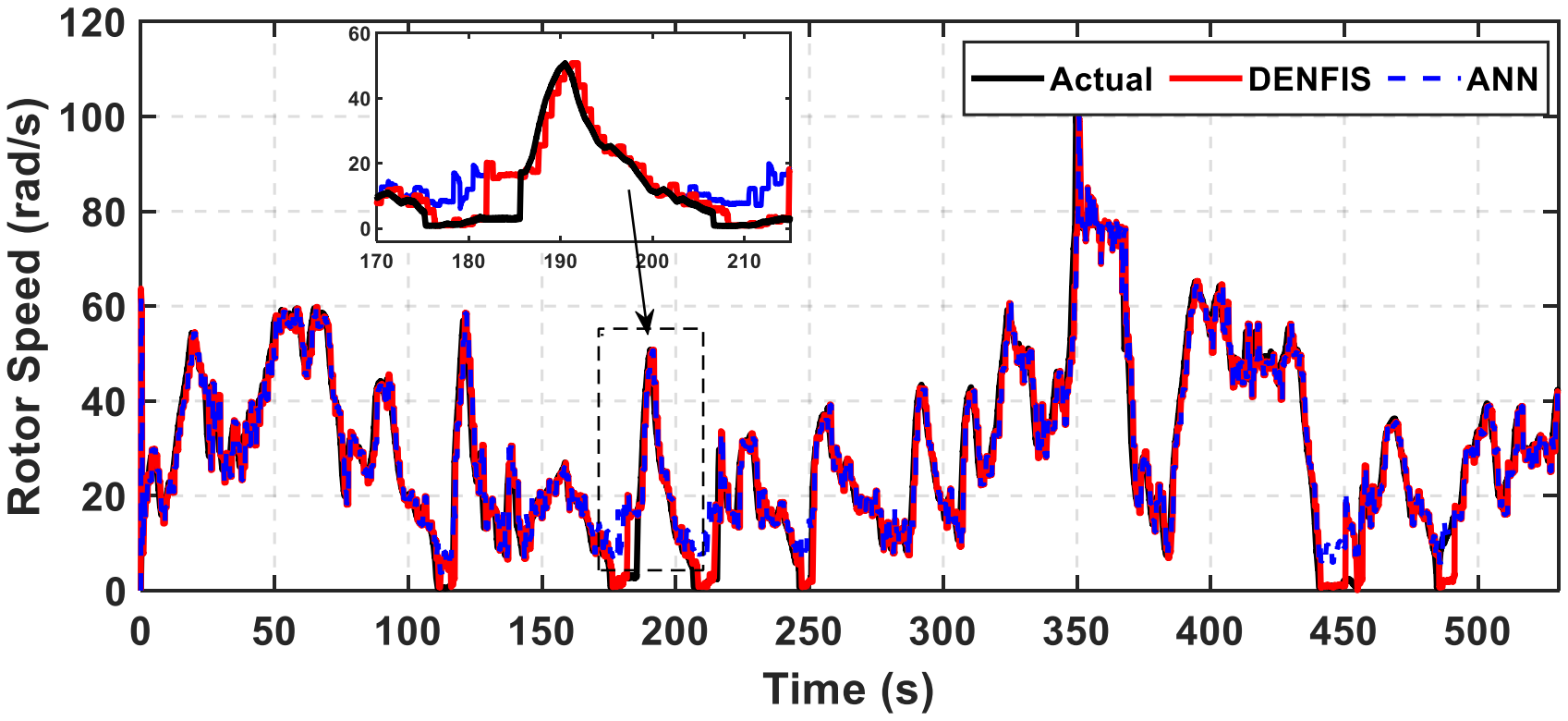

**Figure 14:** Rotor speed

### *Case 2:* MPPT Operation (Region III)

In Region III, the control objectives change from maximum energy capture to turbine protection and rated-power regulation. Once the rated operating limit is reached, the controller prevents excessive rotor acceleration, evaluates transient response during saturation and maintains electrical power output within allowable limits.

As shown in Figs. 15 and 16, the converter power and rotor-speed responses further validate the effectiveness of the MPPT schemes, namely Actual-DENFIS, FTDNN-DENFIS, and FTDNN-ANN. Similar trends to those observed in Region II are evident; however, once the rated operating limit is reached, the controllers successfully transition from maximum power tracking to power-limited operation. Despite the power saturation constraint, no significant oscillations, overshoot, or instability are observed in either the rotor-speed response or the converter output power. The results indicate that all these approaches maintain stable operation during power-limiting conditions, with smooth regulation of both electrical and mechanical variables. The absence of noticeable speed excursions, power fluctuations, or control chattering suggests effective damping of disturbances introduced by wind-speed variations and forecasting uncertainty. Furthermore, the close agreement between the forecast-assisted models and the Actual-DENFIS benchmark demonstrates that the use of predicted wind-speed inputs does not compromise system stability in Region III operation. These findings confirm that the proposed MPPT framework can reliably enforce rated-power constraints while preserving dynamic stability, making it a suitable candidate for practical implementation in PMSG-based WECS applications.

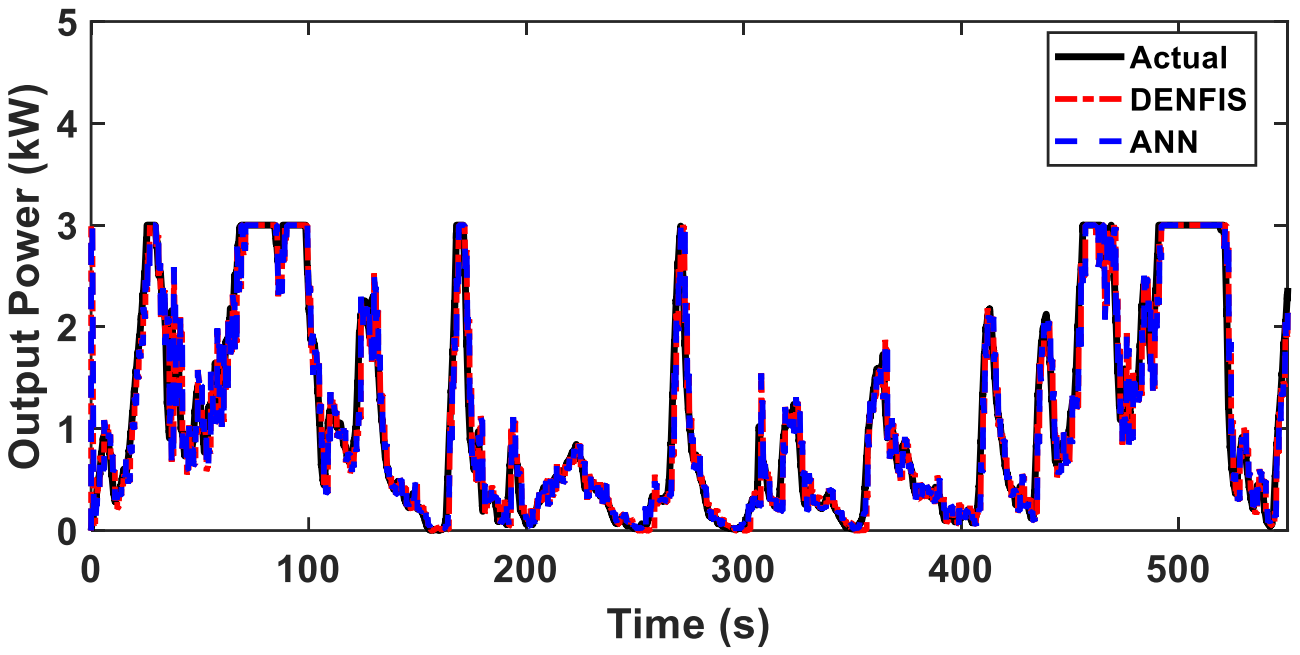

**Figure 15**, Converter power,

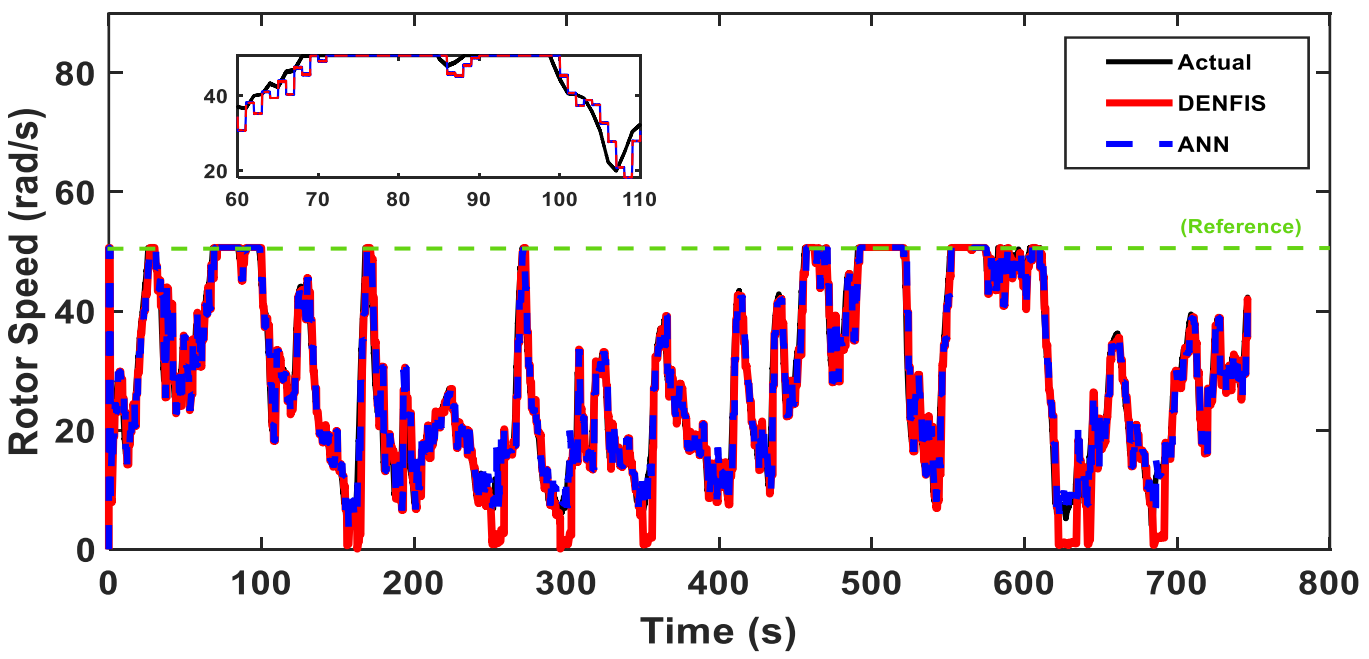

**Figure 16** Rotor speed

### (ii) Discussion of Quantitative Performances

- **Uncertainty and model error analysis**

Table 6 compares the power-tracking performance of the FTDNN-DENFIS and FTDNN-ANN models using the Actual-DENFIS output as the reference, or baseline case. The comparison is based on the MAE, RMSE, and the $R^2$, which quantify the extent to which the forecast-assisted controllers reproduce the power output obtained using the measured wind-speed signal.

**Table 6:** Performance Metrics of the power output

| Model | MAE | RMSE | $R^2$ |
| --- | --- | --- | --- |
| FTDNN-DENFIS | 0.1597 | 0.2705 | 0.933 |
| FTDNN-ANN | 0.1557 | 0.2684 | 0.934 |

The results show that both forecast-assisted models closely replicate the baseline power response, as evidenced by the low error values and high $R^2$ coefficients. The FTDNN-ANN model achieves a slightly lower MAE (0.1557) and RMSE (0.26842) than FTDNN-DENFIS (MAE = 0.15971, RMSE = 0.27057), indicating a marginally smaller deviation from the Actual-DENFIS power output. Similarly, the $R^2$ value for FTDNN-ANN (0.93419) is slightly higher than that of FTDNN-DENFIS (0.93313), suggesting a marginally stronger agreement with the reference response. However, the differences between the two forecast-assisted approaches are minimal. Both models achieve $R^2$ values greater than 0.93, demonstrating a strong correlation with the Actual-DENFIS output and confirming that the use of predicted wind-speed inputs does not significantly degrade power-tracking performance. Overall, the results indicate that both FTDNN-DENFIS and FTDNN-ANN provide accurate and stable power regulation, with performance closely matching that obtained using measured wind-speed data. This demonstrates the suitability of forecast-assisted MPPT operation for PMSG-based wind energy conversion systems.

- **Transient Performance Metrics Analysis**

Figure 17 provides a closer view of the power-response dynamics during the first 60 s of operation. It can be observed that the Actual-DENFIS, FTDNN-DENFIS, and FTDNN-ANN controllers do not start from the same operating point.

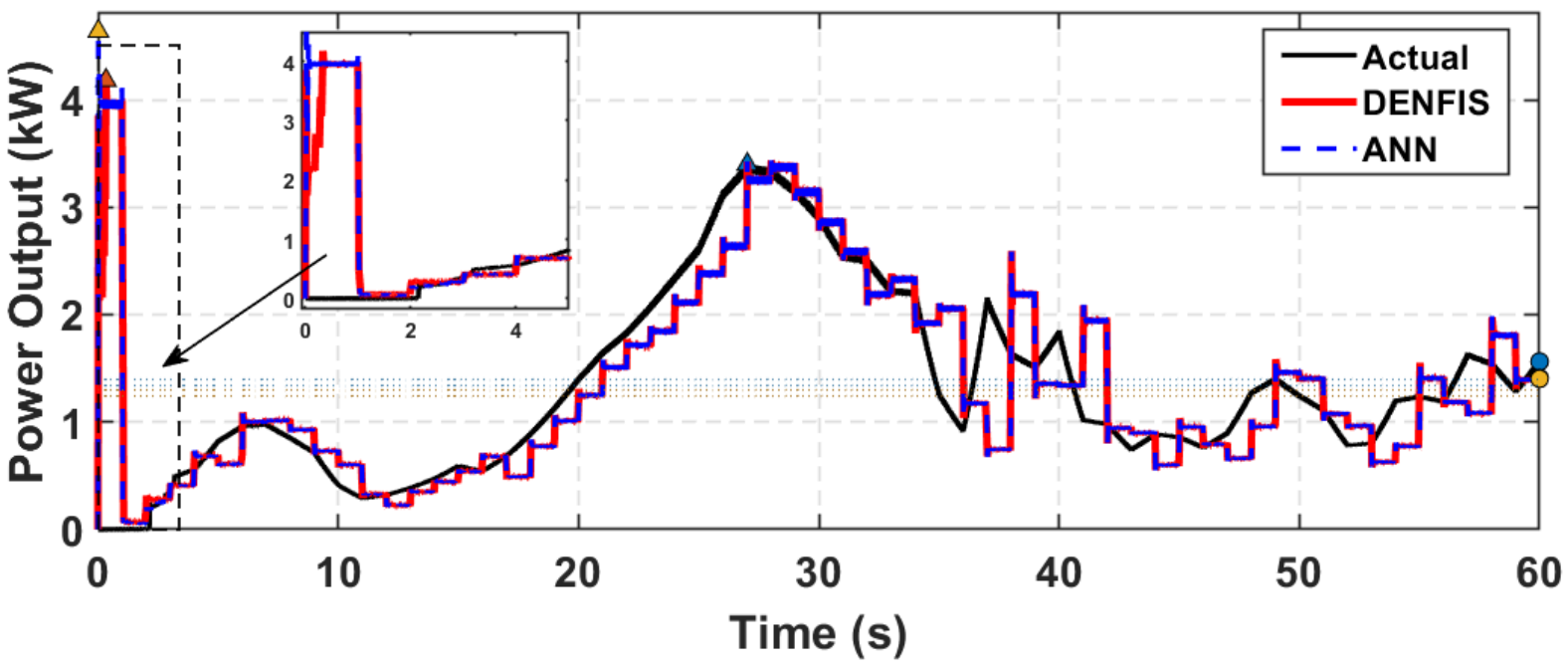

**Figure 17**, Step response

While the Actual-DENFIS response begins at approximately 0 kW, the forecast-assisted controllers initially generate about 4 kW, which is consistent with their corresponding predicted wind-speed values. This behavior indicates that the FTDNN forecasting model anticipates a higher initial wind-speed condition than that measured at the start of the simulation. Consequently, the forecast-assisted MPPT controllers establish a power reference corresponding to the predicted wind resource, rather than waiting for the system dynamics to respond to the measured wind-speed signal. From a control perspective, this demonstrates the forecast-anticipatory nature of the proposed framework, whereby forecasted wind information is used to reduce the dependence on purely reactive control actions. Moreover, the results suggest that the forecast-assisted approach mitigates the initial response lag commonly associated with DENFIS adaptation during start-up. By providing an anticipated estimate of the incoming wind conditions, the controller can operate closer to its desired operating region from the onset of the simulation, thereby improving responsiveness and reducing the effects of initial rule-evolution transients. This observation is further supported by the transient performance metrics presented in Table 7, where both FTDNN-DENFIS and FTDNN-ANN exhibit substantially lower peak, rise, and delay times than the Actual-DENFIS model.

Table 7 compares the transient response characteristics of the Actual-DENFIS, FTDNN-DENFIS, and FTDNN-ANN models.

**Table 7**: Transient Performance Metrics

| Model | **Peak Time (s)** | **Rise Time (s)** | **Delay Time (s)** |
| --- | --- | --- | --- |
| Actual-DENFIS | 27.025 | 17.197 | 4.487 |
| FTDNN-DENFIS | 0.3348 | 0.00294 | 0.0097 |
| FTDNN-ANN | 0.0194 | 0.0032 | 0.0103 |

The results show that both forecast-assisted approaches respond considerably faster than the Actual-DENFIS model. Compared with the baseline case, FTDNN-DENFIS reduces the peak time, rise time, and delay time by approximately 99%. Similarly, FTDNN-ANN achieves reductions of approximately 99.93% in the same metrics. A direct comparison between the forecast-assisted models reveals that FTDNN-ANN reaches its peak response faster, with a peak time approximately 94% lower than that of FTDNN-DENFIS. However, FTDNN-DENFIS exhibits slightly lower rise and delay times, indicating a marginally faster initial reaction to changes in the predicted wind-speed signal. Therefore, the results demonstrate that incorporating wind-speed prediction significantly improves the dynamic response of the WECS. Although both forecast-assisted models exhibit excellent transient performance, FTDNN-DENFIS provides slightly faster response initiation, while FTDNN-ANN reaches steady operation more rapidly. This confirms the effectiveness of prediction-assisted MPPT operation for enhancing controller responsiveness under realistic wind conditions.

- **Model Accuracy and Efficiency Performance Metrics**

To further assess tracking accuracy, a set of integral performance indices is employed, including the Integral Absolute Error (IAE), Integral Squared Error (ISE), Integral Time-weighted Absolute Error (ITAE), and efficiency performance (see Fig 18) of the Actual-DENFIS, FTDNN-DENFIS, and FTDNN-ANN models. Table 8 compares the errors and efficiency of the models.

**Table 8:** Error and Efficiency Performance Metrics

| **Model** | **IAE** | **ISE** | **ITAE** | **Avg Efficiency (%)** |
| --- | --- | --- | --- | --- |
| Actual-DENFIS | 0.0108 | 0.0008 | 0.0007 | 89.24 |
| FTDNN-DENFIS | 0.0045 | 0.1319 | 0.0045 | 87.46 |
| FTDNN-ANN | 0.0374 | 0.0978 | 0.0002 | 87.85 |

**Remark 2:** To ensure that the computed tracking efficiency shown in Fig 18 remains physically meaningful and does not exceed 100%, the efficiency metric is evaluated with respect to the uncapped theoretical aerodynamic power available from the wind $P_{avail} = \frac{1}{2}\rho A C_{p,max} v^3$ rather than the turbine's rated power. This approach provides a more accurate representation of MPPT performance by quantifying the proportion of the available wind energy that is successfully captured and converted by WECS.

The results indicate that the introduction of wind-speed forecasting causes only a modest reduction in average efficiency. Relative to the Actual-DENFIS model, efficiency decreases by approximately 2.0% for FTDNN-DENFIS and 1.6% for FTDNN-ANN. This demonstrates that the forecast-assisted controllers can retain most of the energy-harvesting capability despite operating under prediction uncertainty. From an error perspective, FTDNN-DENFIS achieves the best cumulative tracking performance, reducing the IAE by approximately 58% compared with the Actual-DENFIS benchmark and by nearly 88% compared with FTDNN-ANN. In contrast, FTDNN-ANN exhibits superior performance in terms of ISE and ITAE, achieving approximately 26% lower ISE and 96% lower ITAE than FTDNN-DENFIS. These results suggest that FTDNN-ANN is more effective at suppressing large and persistent errors, whereas FTDNN-DENFIS provides better overall tracking accuracy over the entire simulation period.

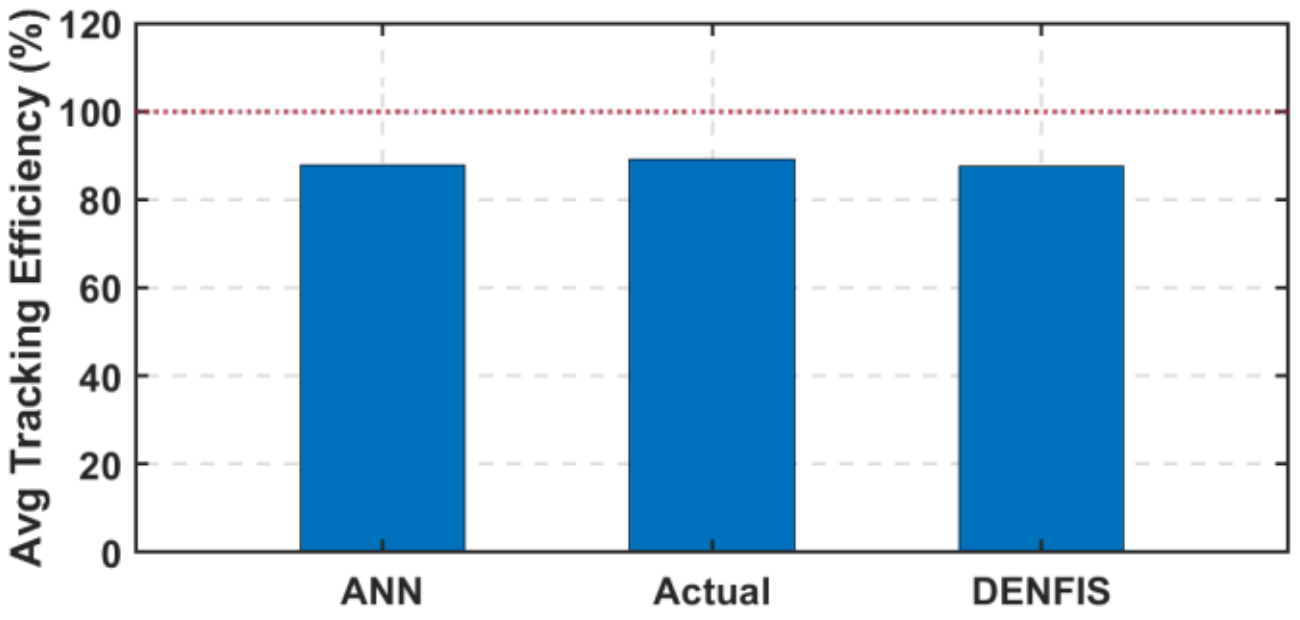

**Figure 18:** Average tacking efficiency

Overall, both forecast-assisted approaches maintain performance close to the measured-wind baseline, confirming that the use of predicted speed inputs introduces only a minor efficiency penalty while preserving satisfactory MPPT performance under realistic operating conditions.

## 7. Conclusion

This paper presented a DENFIS informed based MPPT framework for a PMSG-based wind energy conversion system operating under realistic wind conditions. An FTDNN model was used to predict wind speed from historical wind data, and the resulting forecasted profiles were employed to drive the MPPT controller. The proposed approach was evaluated under both Region II and Region III operating conditions. The results showed that the DENFIS controller successfully maintained the optimal tip-speed ratio and power coefficient in Region II, while ensuring stable power regulation and rotor-speed control in Region III. Comparative analysis between Actual-DENFIS, FTDNN-DENFIS, and FTDNN-ANN demonstrated that the forecast-assisted controllers preserved the tracking performance despite prediction uncertainty, with only a small reduction in overall efficiency. Furthermore, the forecast-assisted schemes exhibited significantly improved transient characteristics, including lower peak, rise, and delay times than the baseline Actual-DENFIS model. This confirms that incorporating predicted wind-speed information shifts the MPPT operation from a purely reactive strategy toward a forecast-anticipatory one, reducing phase lag and improving responsiveness to changing wind conditions, although, using forecasted wind speeds incurs a minor efficiency trade-off compared to ideal measurements. Overall, the results validate the effectiveness of the proposed FTDNN-DENFIS framework and highlight its potential for intelligent MPPT control in next-generation PMSG-based wind energy conversion systems. Future work will investigate advanced forecasting models. In addition, the proposed FTDNN-DENFIS framework will be validated through hardware-in-the-loop (HIL) and real-time experiments.

## Declaration of generative AI and AI-assisted technologies in the manuscript preparation process

During the preparation of this work the author(s) used CHATGPT in order to Rephrase and polish the grammar. After using this tool/service, the author(s) reviewed and edited the content as needed and take(s) full responsibility for the content of the published article.

**Acknowledgments:** This work was supported in part by the Centre of Excellence, Department of Computer Science, University of the Western Cape - South Africa.

**Conflict of Interest:** The authors here declare that there is no conflict of interest.